\IfFileExists{spie.cls}{\documentclass[]{spie}}{\documentclass[10pt,a4paper]{article}
  \usepackage[left=1.93cm,right=1.93cm,top=2.54cm,bottom=3.5cm]{geometry}
  \usepackage{mathptmx}}

\usepackage{amsmath,amssymb}
\usepackage{graphicx}
\usepackage{booktabs}
\usepackage{multirow}
\usepackage{xcolor}
\usepackage{siunitx}
\usepackage{tikz}
\usetikzlibrary{positioning,arrows.meta,fit,calc}
\usepackage[hidelinks]{hyperref}

\providecommand{\keywords}[1]{\par\medskip\noindent\textbf{Keywords:} #1\par}

\newcommand{\zc}{z_\text{c}}
\newcommand{\zuv}{z_{uv}}

\title{Don't Roll the DiCE: Diffusion Certificates for Error Detection in Single-Shot Fringe Projection Profilometry}

\author{Rhys G. Evans\supit{a,*}, Siddhartha Mishra\supit{b}, and Sam Van der Jeught\supit{a}
\skiplinehalf
\supit{a} Industrial Vision Lab (InViLab), Faculty of Applied Engineering, University of Antwerp, Groenenborgerlaan 179, Antwerp, 2020, Belgium\\
\supit{b} Seminar for Applied Mathematics (SAM), Department of Mathematics, ETH Zurich, R\"amistrasse 101, Zurich, 8092, Switzerland}
\authorinfo{\noindent Further author information: (Send correspondence to R.\,G.~Evans)\\R.\,G.~Evans: E-mail: rhys.evans@uantwerpen.be}

\begin{document}
\maketitle

\begin{abstract}
Single-shot fringe projection profilometry recovers a 3D shape from one camera image, which makes it attractive for the inspection of moving parts, but a single image leaves the fringe order ambiguous. Algorithmic single-shot methods resolve this ambiguity robustly, but at the cost of accuracy. Recent hybrid pipelines resolve it with a deep network instead and return, besides the depth map, a label-free trust mask that marks the pixels considered reliable. We audit this mask for a single-shot system in which a fine-tuned Depth Anything V2 network predicts a coarse depth and the wrapped phases of four superimposed fringe carriers, and a ray-wise matcher combines both into the final depth. On real scans of objects not seen in training, 7.4\% of the trusted pixels are more than 5\,mm off, and three quarters of these lie in coherent patches that the neighbour-consistency test behind the trust mask cannot detect. We show that these errors are wrong minima of the four-carrier phase cost, typically 10--35\,mm from the true depth, and that starting the matcher from the network's triangulated projector coordinates instead of its coarse depth removes about a third of them without retraining. We then compare detectors for the remaining errors: fringe-quality maps, matcher statistics, regressor uncertainty, supervised error predictors, and DiCE, a label-free diffusion certificate: a conditional diffusion model of depth given the fringe image that is trained only on correct pairs. Error predictors are the most accurate detectors in distribution (AUROC 0.98 vs 0.96 on unseen objects). DiCE, however, needs no error labels and ranks error severity best. It also detects error types that no error model anticipated, and it meets a conformal risk target when the calibration object changes, at 1.6 times the coverage of the ensembles, the only other detectors that do. On a second scanner, where the pipeline fails, it flags three times as many wrong pixels as the best label-free predictor.
\end{abstract}


\section{Introduction}
\label{sec:intro}

Fringe projection profilometry (FPP) reconstructs the 3D shape of an object from the deformation of a projected fringe pattern\cite{gorthi2010fringe,zhang2018highspeed}. Because a single projector-camera pair reaches sub-millimetre accuracy over a large field of view without touching the part, FPP is a standard tool for full-field inspection. The classical way to reach this accuracy is phase-shift profilometry (PSP): several phase-shifted patterns are projected in sequence, the wrapped phase is computed per pixel, and the phase is unwrapped with additional patterns of other frequencies (temporal phase unwrapping)\cite{zuo2018phase,zuo2016temporal}. The price is acquisition time. Every additional frame is an opportunity for the object or the sensor to move, which limits PSP on production lines, handheld devices and dynamic scenes. \\
Single-shot methods remove this limitation by recovering depth from one image. Fourier-transform profilometry was an early example \cite{takeda1983fourier}; since 2019, single-shot deep-learning structured light profilometry (SS-DL-SLP) trains a neural network to map one fringe image directly to depth or to intermediate phase quantities \cite{vanderjeught2019deep, nguyen2020single, feng2019fringe, zuo2022deep}. These networks reach high accuracy on their training distribution, and their behaviour depends on the dataset\cite{evans2024dataset} and on the projected pattern itself\cite{evans2025pattern}. Studies with simulated sensors have also shown that a network that regresses depth directly tends to rely on the shape and context of the object rather than on the fringes, a shortcut that predicting the phase first reduces \cite{haroon2026diagnosing, haroon2026phical}. A single wrapped phase, however, is periodic, so the fringe order remains unknown and must come from elsewhere. \\
The system studied in this paper is PG-MCPM\cite{evans2026physics}, a hybrid single-shot pipeline from earlier work by the same authors. One image of four superimposed fringe carriers is fed to a fine-tuned Depth Anything V2 network \cite{yang2024depthv2}, which predicts both a coarse metric depth and the wrapped phases of the four carriers. A ray-wise matcher then combines these two cues through the calibrated camera-projector geometry: the coarse depth selects the fringe order, and the phases place the depth within it (Sec.~\ref{sec:pipeline}). On objects not used for training, 86.7\% of the evaluated pixels lie within 1\,mm of a multi-frame reference. The pipeline also returns a \emph{trust mask}, computed without any reference, that marks a pixel as reliable when its depth agrees with that of its neighbours.\\
For inspection, this mask is the part of the output that matters most. A measurement system that is wrong on a few per cent of the surface is still useful if it knows where it is wrong; one that reports wrong pixels as trusted is not. The neighbour-consistency test removes isolated outliers, but it is by construction blind to errors that are locally consistent. Whether such errors occur, how often, and how they can be detected without a reference measurement are the questions of this paper. They are instances of two broader problems in machine learning: uncertainty quantification (UQ), i.e.\ estimating how wrong a prediction is likely to be, and out-of-distribution (OOD) detection, i.e.\ recognising inputs or predictions that differ from what the model was trained on. Both have received little attention in learned FPP so far, and existing work addresses the wrapped-phase estimate rather than the final depth (Sec.~\ref{sec:related}).\\
We audit the trust mask on real scans with a precise multi-frame reference, explain the mechanism behind the errors it accepts, and compare two families of detectors for those errors. The first family is \emph{task-specific}: detectors that are designed for, or trained on, the errors of this pipeline. The second is \emph{task-agnostic}: a diffusion \emph{certificate}, following Raoni\'c et al.\cite{raonic2025certificate}, which learns what correct pairs of fringe image and depth look like and flags any pair that departs from them, without ever seeing an error. We call our certificate DiCE (Diffusion Certificate for Error detection). The title of the paper is a play on this name. Accepting the trust mask as it stands amounts to a gamble on every pixel, a roll of the dice whose outcome is only known once a reference measurement is available. DiCE replaces that gamble with a check that needs no reference. Our main contributions are summarised as follows.
\begin{enumerate}
  \item \textbf{Audit of the trust mask.} On real scans, we measure how many trusted pixels are wrong, how the errors are shaped and why the local test cannot see them (Sec.~\ref{sec:audit}).
  \item \textbf{Error mechanism.} The residual errors are wrong minima of the four-carrier phase cost, mostly 10--35\,mm off rather than whole fringe orders. For 79\% of the wrong pixels on unseen objects, a depth within 5\,mm of the reference is among the matcher's own alternative minima, but choosing among them per pixel failed.
  \item \textbf{Calibration-aware matcher start.} Triangulating the network's projector coordinates $(u,v)$ with the rig calibration, instead of using its coarse depth, lowers the share of wrong trusted pixels on unseen objects from 7.4\% to 5.1\%, without retraining (Secs.~\ref{sec:uv} and~\ref{sec:res-uvstart}).
  \item \textbf{Comparison of detectors.} We compare quality maps, matcher cost and margin, regressor uncertainty, supervised error predictors and DiCE, in distribution and under five shifts: synthetic error types outside the predictors' error model, a second regressor, a changed pipeline, a change of object for risk calibration, and a second scanner (Secs.~\ref{sec:res-id} and~\ref{sec:res-shift}).
\end{enumerate}
The comparison is deliberately one between a specialist and a generalist. The error predictors are trained to classify this pipeline's errors; DiCE is trained only on correct data. The specialists win in distribution, and this is reported plainly; the shift tests then show where the generalist's breadth matters.

The remainder of the paper is organised as follows. Section~\ref{sec:related} discusses related work on uncertainty in fringe analysis and in learned depth, and on generative certificates. Section~\ref{sec:method} describes the single-shot pipeline under audit, the calibration-aware matcher start and the detectors. Section~\ref{sec:system} describes the real scans and the evaluation protocol, and Sec.~\ref{sec:results} presents the results. Section~\ref{sec:discussion} discusses the findings and their limitations, and Sec.~\ref{sec:conclusion} concludes.

\section{Related work}
\label{sec:related}

\paragraph{Uncertainty in fringe analysis.}
Feng et al.\cite{feng2021bayesian} were the first to attach an uncertainty to a learned fringe analysis: a Bayesian convolutional network retrieves the phase from a single fringe pattern together with a map of its uncertainty. Kong et al.\cite{kong2026composite} use a heteroscedastic snapshot ensemble for single-shot composite FPP, also on the wrapped-phase quantities. Haroon et al.\cite{haroon2026phical} add pixel-wise conformal uncertainty to a phase-predicting network, on synthetic data and with the fringe order supplied as an auxiliary input. These works address the phase estimate. The errors studied here arise after it, in the choice of depth along the ray, and are studied here on real data.

\paragraph{Confidence in learned depth.}
Stereo and monocular depth methods estimate confidence from cost-volume statistics or from the spread of several predictions. Diffusion-based depth models do the latter by drawing several samples per image\cite{wei2024d3roma,jun2025perfecting}. For regression networks in general, deep ensembles\cite{lakshminarayanan2017ensembles} and Monte Carlo (MC) dropout\cite{gal2016dropout} are the standard baselines; both are included here, applied to the full pipeline.

\paragraph{Generative certificates.}
A different approach to trust does not ask the regressor how uncertain it is, but asks a separate model whether the regressor's output is plausible. Raoni\'c, Mishra and Lanthaler\cite{raonic2025certificate} train a score-based diffusion model\cite{song2021sde} on correct pairs of input and output, and score the prediction of a frozen regressor by the likelihood of the (input, prediction) pair under that model. A pair that resembles the training pairs receives a high likelihood; a wrong prediction, or an input unlike the training data, receives a low one. Because the diffusion model never sees an error, the score is \emph{task-aware} (it judges the prediction, not only the input) without being trained on any particular error. They compute the likelihood with the probability-flow ordinary differential equation (ODE) and average it over the output. DiCE follows their construction with the GenCFD denoiser\cite{molinaro2024gencfd} in the EDM formulation\cite{karras2022edm}, but keeps the score per pixel and, because the ODE likelihood was both weaker and about 75 times slower in this setting (Sec.~\ref{sec:cert}), uses a denoising-score form instead.

\section{Method}
\label{sec:method}

This section describes the single-shot pipeline under audit, a proposed calibration-aware start for its matcher, and the detectors compared for the wrong pixels that the trust mask accepts.

\subsection{Single-shot pipeline}
\label{sec:pipeline}
\begin{figure}[t]
\centering
\begin{tikzpicture}[
  box/.style={draw, rounded corners=2pt, align=center, font=\footnotesize, minimum height=0.95cm, inner sep=3pt},
  data/.style={box, fill=gray!8},
  net/.style={box, fill=blue!7},
  det/.style={box, fill=orange!10},
  arr/.style={-{Stealth[length=2mm]}, thick},
  node distance=0.45cm and 0.5cm]
\node[data] (img) {one fringe image\\$832\times1024$\\(4 carriers)};
\node[net, right=of img] (dav2) {fine-tuned\\Depth Anything V2\\+ phase / order heads};
\node[box, right=1.1cm of dav2, yshift=0.7cm] (z0) {coarse depth $\zc$\\+ wrapped phases};
\node[box, right=1.1cm of dav2, yshift=-0.7cm] (uv) {projector $(u,v)$\\$\to$ triangulate: $\zuv$};
\node[net, right=0.9cm of z0, yshift=-0.7cm] (match) {ray-wise matcher\\(4-carrier phase cost)};
\node[data, right=of match] (out) {final depth\\+ trust mask\\($9\times9$ median)};
\node[det, text width=15.2cm] (dets) at ($(img.west)!0.5!(out.east) + (0,-2.0)$) {\textbf{detectors of
  wrong trusted pixels:} quality maps $\cdot$ matcher cost / margin $\cdot$ regressor UQ $\cdot$ error predictors
  (trained on errors) $\cdot$ \textbf{DiCE} $s_i(z\mid I)$ (trained on correct pairs only)};
\draw[arr] (img) -- (dav2);
\draw[arr] (dav2.east) -- ++(0.35,0) |- (z0.west);
\draw[arr] (dav2.east) -- ++(0.35,0) |- (uv.west);
\draw[arr] (z0.east) -- ++(0.3,0) |- (match.west);
\draw[arr, dashed] (uv.east) -- ++(0.3,0) |- (match.west);
\draw[arr] (match) -- (out);
\draw[arr] (out.south) -- (out.south |- dets.north);
\draw[arr, gray] (img.south) -- (img.south |- dets.north);
\end{tikzpicture}
\caption{The pipeline under audit\cite{evans2026physics} and where the detectors attach. The network predicts a coarse depth $\zc$, the wrapped phases of the four carriers and, with an auxiliary head, the projector coordinates $(u,v)$. The published pipeline starts the matcher from $\zc$; Sec.~\ref{sec:uv} starts it from $\zuv$, the projector coordinates triangulated with the rig calibration (dashed). Every detector scores the final depth of the trusted pixels; DiCE reads only the fringe image and the final depth.}
\label{fig:pipeline}
\end{figure}
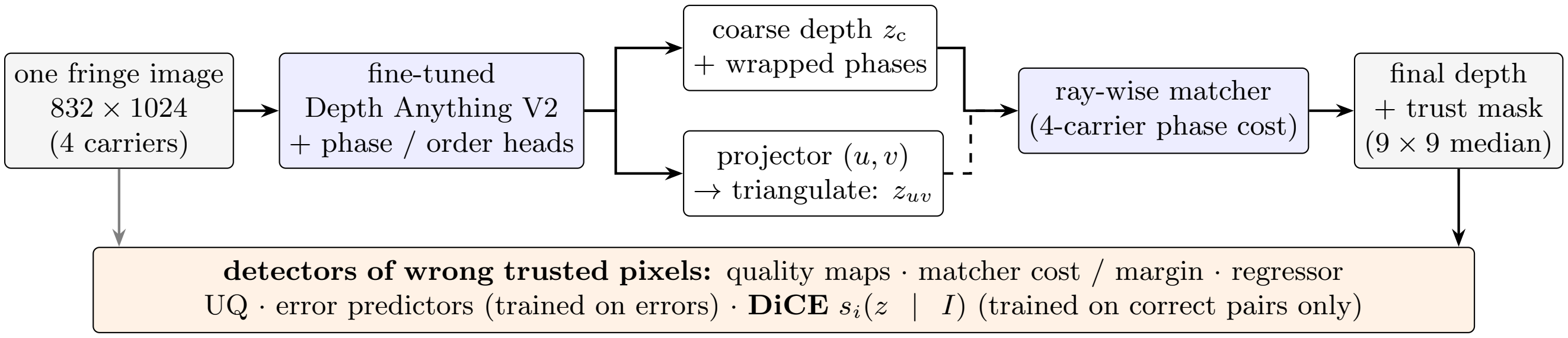

This paper builds on PG-MCPM\cite{evans2026physics}, the single-shot pipeline of earlier work by the same authors; it is summarised here to the extent needed to follow the audit. The pipeline is frozen throughout this paper; nothing here retrains it. Figure~\ref{fig:pipeline} gives an overview.

\paragraph{Projected pattern.}
The projector shows a single image that is the sum of four sinusoidal carriers $c=1\dots4$: two along the projector $x$ axis, with periods $P_c$ of 10.67 and 16 projector pixels, and two along the $y$ axis with the same periods. The camera records one $832\times1024$ image of the object under this pattern. The rig is calibrated, so that a point at depth $z$ on the camera ray of a pixel maps to a known projector coordinate $(u(z),v(z))$, lens distortion included.

\paragraph{Network.}
A Depth Anything V2 network\cite{yang2024depthv2} (a DINOv2 vision-transformer encoder with a dense-prediction decoder), fine-tuned on rendered and real scans of the same rig, predicts a coarse metric depth $\zc$ for every pixel. Because the 14-pixel patches of the encoder cannot resolve a 10.67-pixel fringe period, a small full-resolution CNN branch feeds a phase head, which predicts the sine and cosine of the four wrapped phases $\varphi_c$. A third, auxiliary head (the \emph{order head}) predicts the absolute projector coordinates $(u,v)$ of each pixel. In the published pipeline this head only shapes the features during training; Sec.~\ref{sec:uv} puts its output to use.

\paragraph{Ray-wise matcher.}
Neither output suffices on its own: on unseen objects the coarse depth has a mean absolute error of about 9\,mm, and the wrapped phases are precise but periodic. The matcher therefore searches along each camera ray for the depth that agrees best with both. If $\hat\varphi_c(z) = 2\pi\,q_c(z)/P_c \bmod 2\pi$ is the phase that carrier $c$ would show at depth $z$, with $q_c$ the projector $u$ or $v$ coordinate according to the carrier orientation, it minimises
\begin{equation}
  J(z) = \frac{C}{\sigma_\varphi^2}\sum_{c} w_c\big[1-\cos\big(\varphi_c - \hat\varphi_c(z)\big)\big]
        + \frac{1}{2}\left(\frac{z-\zc}{\sigma_\text{c}}\right)^2,
  \label{eq:cost}
\end{equation}
with normalised carrier weights $w_c$, $C=4$, phase noise $\sigma_\varphi = 0.6$\,rad and prior width $\sigma_\text{c} = 10$\,mm. The first term is the phase misfit of all four carriers; the second is a Gaussian prior centred on the coarse depth. The search covers $\zc\pm40$\,mm. Because the phase term is periodic, $J$ has several local minima along each ray: all four carriers agree again every 66\,mm at the 0.35\,m working distance (the \emph{ambiguity period}), and subsets of carriers agree at shorter spacings (15\,mm for the two 16-pixel carriers alone). As long as the coarse depth is closer to the true depth than to any competing minimum, the prior makes the correct minimum the deepest. The coarse depth thus selects the fringe order and the phases fix the depth within it, to a fraction of a millimetre. The matcher returns the final depth on a stride-2 grid ($416\times512$), together with its cost at the chosen minimum and the margin to the next minimum.

\paragraph{Trust mask.}
A matched pixel is \emph{trusted} when its depth lies within 1\,mm of the median of its $9\times9$ neighbourhood. Pixels that deviate by more than 3\,mm are re-matched with the median as the centre of a narrower prior, and pixels outside the matched set are filled by interpolation\cite{evans2026physics}. The mask needs no reference, which is its appeal: it is the pipeline's own statement of which pixels can be used. Its weakness follows from the same construction. A patch of pixels that all converged to the same wrong minimum agrees with its own median and is trusted.

\subsection{Calibration-aware matcher start}
\label{sec:uv}
As Sec.~\ref{sec:audit} will show, the wrong minima are seeded by the coarse depth $\zc$, which the network predicts as a monocular depth estimate, without access to the rig calibration. The order head, however, predicts the absolute projector coordinates $(u,v)$ of each pixel in the same forward pass. Triangulating each camera ray with the projector ray through $(u,v)$, using the rig calibration, gives a second coarse depth $\zuv$. The matcher is then started from $\zuv$ instead of $\zc$, with $\zc$ kept where triangulation fails. Nothing is retrained, and the extra cost is one triangulation per scan. One caveat concerns independence: the order head receives $\zc$ as one of its inputs. Its output barely depends on it, however; when the reference depth is fed in place of $\zc$, the predicted $(u,v)$ do not change measurably. So $\zuv$ is not independent of the network, but it does not inherit the depth bias of $\zc$. Its effect on the trust mask is reported in Sec.~\ref{sec:res-uvstart}.

\subsection{Baseline detectors}
\label{sec:detectors}
The detectors fall into two families, grouped by what they assume. The \emph{task-specific} detectors below are trained on, or designed for, the errors of this pipeline. The \emph{task-agnostic} certificate DiCE (Sec.~\ref{sec:cert}) is trained only on correct pairs of fringe image and depth and never sees an error. Every detector outputs a per-pixel suspicion score for the trusted pixels of the final depth.

\begin{itemize}
  \item \textbf{Matcher cost and margin}: by-products of the matcher that come at no extra cost. A high cost at the chosen minimum, or a small margin to the next minimum, signals an uncertain choice.
  \item \textbf{Fringe quality maps}: the minimum fringe modulation and the Gabor amplitude per carrier, the usual indicators of an unreliable phase in classical fringe analysis.
  \item \textbf{Regressor uncertainty}: the per-pixel spread of the final depth over a deep ensemble of 5 fine-tuned members\cite{lakshminarayanan2017ensembles}, over a 5-snapshot ensemble (checkpoints of one training run), and over MC dropout with 5 samples\cite{gal2016dropout}, as well as the predicted scale of a heteroscedastic Laplace head. Each member runs the full pipeline, matcher included. The spread is minimum-filtered over $9\times9$ pixels, which was the better variant for all four.
  \item \textbf{Supervised error predictors}: a convolutional U-Net that predicts the probability $P(|e|>5\,\text{mm})$ that a pixel is bad, from the fringe image and the final depth (\texttt{fd}), optionally with the matcher outputs as additional inputs (\texttt{fdm}). These predictors are trained on the pipeline's real errors at the 42 training positions. A \emph{label-free} variant (EP12) is trained only on synthetic renders into which depth errors are injected (blobs offset by 5--60\,mm, $256\times256$ crops). It sees no real error label, but its offset range was read off the real error statistics, and it selects its checkpoint on real labelled validation scans; both count as indirect supervision. The predictors received a hyper-parameter sweep of 21 runs (steps, learning rate, crop size, inputs) and three seeds each, and EP12 is the best configuration of the sweep. They are therefore strong, tuned opponents for DiCE.
\end{itemize}

\subsection{Diffusion certificate (DiCE)}
\label{sec:cert}
\begin{figure}[t]
\centering
\begin{tikzpicture}[
  box/.style={draw, rounded corners=2pt, align=center, font=\footnotesize, minimum height=1.05cm, inner sep=3pt},
  data/.style={box, fill=gray!8},
  net/.style={box, fill=blue!7},
  det/.style={box, fill=orange!10},
  arr/.style={-{Stealth[length=2mm]}, thick},
  side/.style={-{Stealth[length=2mm]}, thick, black!55},
  thumb/.style={inner sep=0pt},
  lab/.style={font=\scriptsize, align=center, inner sep=1pt},
  head/.style={font=\footnotesize\bfseries, anchor=west, inner sep=0pt}]
\node[head] at (-0.2, 1.45) {(a) Training (correct pairs only)};
\node[data, text width=3.7cm] (pairs) at (1.75, 0) {correct pairs $(I, z)$:\\synthetic renders and\\real scans (42 positions)};
\node[box, text width=2.2cm] (noiseA) at (5.35, 0) {add noise\\$z + \sigma\epsilon$\\random $\sigma$};
\node[net, text width=3.7cm] (denA) at (9.1, 0) {denoiser $D(\,\cdot\,, \sigma \mid I)$\\GenCFD U-ViT (EDM)\\86\,M parameters};
\node[box, text width=2.8cm] (loss) at (13.3, 0) {denoising loss\\$\lVert D - z \rVert^2$};
\draw[arr] (pairs) -- (noiseA);
\draw[arr] (noiseA) -- (denA);
\draw[arr] (denA) -- (loss);
\draw[side] (loss.north) -- ++(0,0.45) -| node[lab, pos=0.25, above] {update $D$} (denA.north);
\draw[side] (pairs.south) -- ++(0,-0.4) -| node[lab, pos=0.3, below] {fringe image $I$ as condition} ([xshift=-0.9cm]denA.south);
\node[head] at (-0.2, -1.65) {(b) Scoring at test time};
\node[thumb] (I) at (1.05, -2.65) {\includegraphics[width=1.9cm]{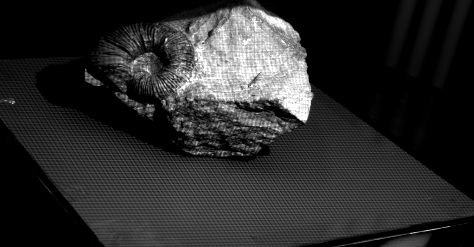}};
\node[thumb] (z) at (1.05, -3.85) {\includegraphics[width=1.9cm]{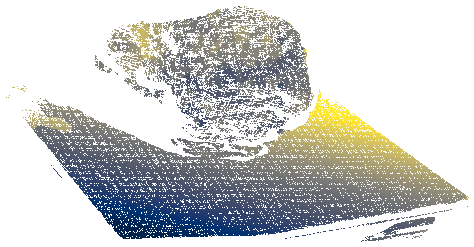}};
\node[lab, left=1pt of I, rotate=90, anchor=south] {fringe $I$};
\node[lab, left=1pt of z, rotate=90, anchor=south] {depth $z$};
\node[box, text width=2.2cm] (tiles) at (3.85, -3.25) {$128\times128$ tiles\\(41 per scan)};
\node[thumb] (zn) at (6.4, -3.25) {\includegraphics[width=1.9cm]{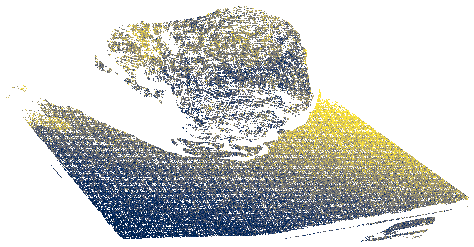}};
\node[lab, above=1pt of zn] {$z + \sigma\epsilon$};
\node[lab, below=1pt of zn, text width=2.8cm] {12 levels $\sigma$ (6--650\,mm)\\$\times$ 4 noise draws};
\node[net, text width=2.6cm] (denB) at (9.1, -3.25) {same denoiser $D$\\(frozen)};
\node[box, text width=3.0cm] (err) at (12.55, -3.25) {per-pixel error\\$(D - z)_i^2 / \sigma^2$, averaged\\$\Rightarrow s_i$, Eq.~\eqref{eq:dsm}};
\node[thumb] (sc) at (15.8, -3.25) {\includegraphics[width=1.9cm]{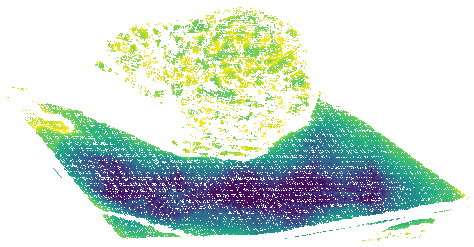}};
\node[lab, above=1pt of sc] {suspicion $-s_i$};
\node[lab, below=1pt of sc, text width=1.9cm] {Hann-stitched;\\trusted px,\\rank-scaled};
\draw[arr] (I.east) -- ++(0.3,0) |- (tiles.west);
\draw[arr] (z.east) -- ++(0.3,0) |- (tiles.west);
\draw[arr] (tiles) -- (zn);
\draw[arr] (zn) -- (denB);
\draw[arr] (denB) -- (err);
\draw[arr] (err) -- (sc);
\draw[side, dashed] (denA.south) -- node[lab, right, pos=0.5] {trained weights} (denB.north);
\node[det, anchor=north west, text width=16.3cm, align=left, font=\scriptsize] (cmp) at (-0.2, -4.95) {%
\setlength{\tabcolsep}{4pt}\begin{tabular}{@{}p{2.1cm}p{6.7cm}p{6.9cm}@{}}
 & \textbf{Raoni\'c et al.}\cite{raonic2025certificate} & \textbf{DiCE (this work)}\\
likelihood & probability-flow ODE solve with Hutchinson divergence estimate & denoising-score bound, Eq.~\eqref{eq:dsm}: no ODE solve, 48 denoiser calls per tile\\
granularity & one score per output, averaged over the field & one score per pixel, so wrong patches are localised\\
cost, one scan & 413\,s (ODE on the same denoiser) & 5.5\,s (about 75 times less)\\
\end{tabular}};
\end{tikzpicture}
\caption{DiCE, the diffusion certificate. (a) A conditional denoiser learns which depth maps are compatible with a fringe image, from correct pairs only. (b) At test time, the pipeline's depth is noised at 12 levels and passed through the frozen denoiser; where the depth does not fit the fringes, the denoiser pulls it towards a more plausible depth, and the per-pixel reconstruction error, accumulated over noise levels, is the suspicion score. The depth is scored, never re-predicted. Thumbnails: the unseen fossil scan of Fig.~\ref{fig:example}. (c) What DiCE changes with respect to the certificate of Raoni\'c et al.; the ODE likelihood is kept as an ablation.}
\label{fig:dice}
\end{figure}

\paragraph{Idea.}
A diffusion model learns a distribution by learning to remove noise. During training, a correct depth map $z$ is corrupted with Gaussian noise of standard deviation $\sigma$, and a denoiser $D$ is trained to recover $z$ from the noisy version, given the fringe image $I$ as a condition. A denoiser trained this way on correct pairs only learns what depth maps are compatible with a given fringe image. At test time, noise is added to the pipeline's depth and the denoiser is asked to remove it. Where the depth is consistent with the fringes, the denoiser returns it nearly unchanged. Where it is not, for instance a patch at a wrong minimum that does not fit the object's shape or the fringe deformation at its border, the denoiser pulls it towards a more plausible depth, and the reconstruction error is large. This error, accumulated over noise levels, is the score of DiCE. Figure~\ref{fig:dice} shows the workflow and what it changes with respect to the certificate of Raoni\'c et al.

\paragraph{Training.}
DiCE is a conditional diffusion model of depth given the fringe image, $p(z\mid I)$, trained on correct pairs only. These are synthetic renders of the same rig with their exact depth (three scene sets with varied materials) and real pairs from the 42 training positions with their reference depth (25\% of each batch, with the loss masked to valid reference pixels). The denoiser is the GenCFD U-ViT\cite{molinaro2024gencfd}, a U-Net with axial attention (channels 64--128--256--512, four blocks per level, eight heads, 86\,M parameters), in EDM preconditioning\cite{karras2022edm} with reflect padding. It is trained on $128\times128$ crops of the stride-2 grid with locally contrast-normalised fringe input, for 200k steps (batch 16, Adam, learning rate $2\times10^{-4}$, exponential moving average 0.9999). This model is DiCE; a four times smaller variant, DiCE-Lite (22\,M parameters), is the fast alternative.

\paragraph{Scoring.}
At test time the pipeline's depth is scored, never re-predicted. For a variance-exploding diffusion model, the negative log-likelihood of a sample is bounded by a weighted sum over noise levels of the denoising error, and this bound is a sum over pixels. DiCE keeps one term per pixel $i$,
\begin{equation}
  s_i(z) = -\frac{1}{2}\,\mathbb{E}_{\sigma,\epsilon}\!\left[
      \frac{\big(D(z+\sigma\epsilon,\sigma\mid I) - z\big)_i^2}{\sigma^2}\right],
  \label{eq:dsm}
\end{equation}
where $\epsilon$ is standard Gaussian noise and $\sigma$ runs over a log-uniform grid of 12 levels from 0.01 to 1 in normalised units (about 6--650\,mm), with 4 noise draws per level. A high $s_i$ means that pixel $i$ is plausible; the suspicion score is $-s_i$. Full scans are scored as 41 overlapping tiles, stitched with Hann weights.

The probability-flow ODE likelihood used by Raoni\'c et al.\cite{raonic2025certificate,song2021sde} was computed as well, kept per pixel by retaining the summands of the Hutchinson divergence estimate and integrated with an adaptive Bogacki--Shampine solver. It was clearly weaker than Eq.~\eqref{eq:dsm} at every probe count and tolerance tested (AUROC 0.72 vs 0.89 on all scans, for an early model) and costs about 75 times as much (Table~\ref{tab:cost}), so it is reported only as an ablation.

\paragraph{Design ablations.}
Over 35 variants of DiCE (3 seeds for the finalists), three choices mattered: training length (60k to 200k steps with exponential moving average, $+0.02$ AUROC), width ($+0.01$, saturated beyond channels 64--512), and varied training materials ($+0.006$--$0.011$). Depth, 400k steps, larger crops (worse beyond 128), fringe normalisation and a real-pair share above 25\% did not help. Narrowing the noise range to $\sigma\geq0.03$ raises pixel AUROC by about 0.02 on whole scans but loses a fifth of the detected wrong patches and worsens the point-cloud metric. Since that range was chosen on the evaluation scans, the default range is reported throughout.

\section{Experimental setup}
\label{sec:system}

\subsection{Data}
All real objects were scanned on a turntable with the same projector-camera rig used to train the pipeline. The reference depth of each scan is computed from a multi-frame phase-shift decode of the projector coordinates, triangulated with the rig calibration. It differs from the raw point-cloud label by a median of 0.28\,mm, and a CAD model of the benchmark object confirms it to a mean absolute error of 0.20\,mm\cite{evans2026physics}. Only illuminated pixels with a valid reference are evaluated, since only there does the image carry fringe information.

Table~\ref{tab:data} lists the evaluation scans. The \emph{unseen} group consists of 9 scans of two objects (fossil and benchmark) that appear in no training or tuning step of the pipeline or of any detector. It is the group that best represents deployment on new parts. Learned detectors are trained on 42 other turntable positions of three seen objects; none of these positions is an evaluation scan or its turntable neighbour.

\begin{table}[t]
\centering
\caption{Real scans. Evaluation scans of seen objects are at turntable positions not used for training.}
\label{tab:data}
\begin{tabular}{lccl}
\toprule
object & evaluation scans & detector training positions & role \\
\midrule
figurine (DOS2)        & 8 & 21 & seen \\
maiden bell            & 8 & 17 & seen \\
angel                  & 8 & 4  & seen \\
restoration            & 8 & -- & seen by the pipeline only \\
fossil                 & 8 & -- & unseen \\
benchmark              & 1 & -- & unseen \\
\midrule
total                  & 41 & 42 & \\
\bottomrule
\end{tabular}
\end{table}

\subsection{Evaluation protocol}
\label{sec:protocol}
A trusted pixel is called \emph{bad} when its final depth is more than 5\,mm from the reference, $|z_\text{final} - z_\text{ref}| > 5$\,mm, and \emph{good} otherwise. This threshold separates the two populations cleanly: most trusted pixels are within a millimetre, and the bad ones are typically centimetres off (Sec.~\ref{sec:audit}). Every detector outputs a per-pixel suspicion score, and a good detector gives bad pixels higher scores than good ones. The following measures are used.
\begin{itemize}
  \item \textbf{AUROC} (area under the receiver operating characteristic curve): the probability that a randomly drawn bad trusted pixel receives a higher suspicion score than a randomly drawn good one. A value of 1 means perfect separation, 0.5 chance, and a value below 0.5 that the score points the wrong way. It does not depend on a threshold.
  \item \textbf{Rejection curves}: the share of bad pixels among the trusted pixels that remain after the $q$\% most suspicious ones have been rejected. This is what a user of the detector would see.
  \item \textbf{Severity}: the Spearman rank correlation between the score and the error $|z_\text{final} - z_\text{ref}|$ among the bad pixels, i.e.\ whether the score also tells how wrong a pixel is.
  \item \textbf{Point-cloud quality} at fixed coverage: the error of the back-projected points that a detector keeps.
  \item \textbf{Risk control}: how many trusted pixels must be rejected to keep the rate of accepted bad pixels below a target $\alpha$, with a threshold calibrated on other scans (Sec.~\ref{sec:res-risk}). Two calibration splits are used. In the \emph{deploy} split, the threshold is calibrated on scans of the seen objects and tested on the scans of the unseen objects, as in a single hand-over from development to use. In the \emph{leave-one-object-out} (LOOO) split, a protocol taken over from the PG-MCPM evaluation\cite{evans2026physics}, each of the six objects is held out in turn: the threshold is calibrated on scans of the other five objects and tested on all scans of the held-out one, and risk and coverage are averaged over the six folds. LOOO thus tests whether a threshold transfers to an object that played no part in its calibration, which is the situation of a new part type on the line. In both splits the calibration scans are a random half of the available ones; the other half is reserved for fitting the detector fusion.
\end{itemize}
AUROC is reported in four groups: all scans (41 scans), the unseen objects (9 scans), and both restricted to object pixels. For the object-pixel groups, the support plate is removed by a RANSAC plane fit of the reference depth. This removes the easy part of the problem, distinguishing the object from the plate, and leaves the harder question of which object pixels are wrong. Confidence intervals are 90\% intervals of a bootstrap over scans (100 resamples). Every learned detector selects its checkpoints on training-position scans only.

\section{Results}
\label{sec:results}

This section first reports how often and why the trust mask accepts wrong pixels, and how far the calibration-aware start reduces them. It then compares the detectors on real scans, under distribution shift, and in downstream use.

\subsection{Wrong pixels in the trust mask}
\label{sec:audit}
\begin{figure}[t]
\centering
\includegraphics[width=\linewidth]{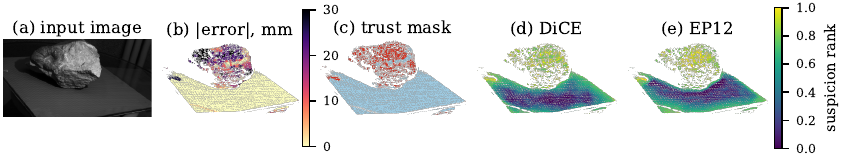}
\caption{One unseen fossil scan (fossil\_000, 18\% of its trusted pixels $>5$\,mm). (a) Input image. (b) Absolute error of the final depth against the reference. (c) Trust mask: untrusted (grey), trusted (blue), trusted and $>5$\,mm off (red); the wrong pixels form patches on the object. (d, e) Suspicion of DiCE and of the label-free error predictor EP12 (Sec.~\ref{sec:detectors}), as percentile rank within the trusted pixels of this scan.}
\label{fig:example}
\end{figure}

\paragraph{Share of wrong trusted pixels.}
On the unseen objects the mask trusts 91\% of the evaluated pixels, and 7.42\% of these trusted pixels are more than 5\,mm off. On all scans the share is 3.30\%. Restricted to object pixels the shares rise to 25.5\% and 8.9\%: the support plate is easy, the objects are not. The errors are not scattered. Of the bad trusted pixels, 76\% (unseen) and 73\% (all scans) lie in connected patches of at least 25 pixels. Inside such a patch every pixel agrees with its neighbours, so the median test accepts it. Figure~\ref{fig:example} shows an example: the red pixels in panel (c) form coherent patches on the body of the fossil.

\begin{figure}[t]
\centering
\includegraphics[width=\linewidth]{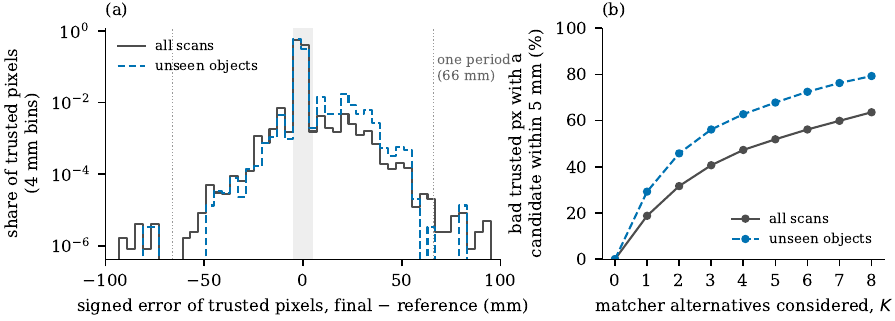}
\caption{Error mechanism. (a) Signed error of all trusted pixels (log scale); the grey band is $\pm5$\,mm, dotted lines mark one ambiguity period. The wrong pixels sit 10--35\,mm away, not at a full fringe order. (b) Share of bad trusted pixels for which the final depth or one of the matcher's first $K$ alternative minima lies within 5\,mm of the reference (an oracle choice).}
\label{fig:mechanism}
\end{figure}

\paragraph{Error mechanism.}
The errors of the trusted pixels are bimodal (Fig.~\ref{fig:mechanism}a). Most trusted pixels are within a millimetre, and the bad ones are mostly 9--35\,mm off (10th to 90th percentile on the unseen objects, median 22\,mm; median 15\,mm on all scans). Almost none are one ambiguity period (66\,mm) off. This is not the failure the design of the matcher would suggest: a wrong fringe order of all four carriers would shift the depth by a full period. Instead, the bad pixels sit at a different local minimum of the cost of Eq.~\eqref{eq:cost} within the search window, seeded by a biased coarse depth $\zc$. A plausible reading, consistent with the error sizes but not tested separately, is that these are minima where a subset of carriers agrees, such as the two 16-pixel carriers with their 15\,mm spacing. Because the wrapped phases at such a minimum are themselves largely consistent, the fringe image inside the patch fits both depths. The evidence of the error lies at the patch border and in the shape of the object, not in the local fringe signal.

\paragraph{Oracle headroom.}
The matcher can return not only its chosen minimum but also its alternative minima per pixel. With 8 alternatives, a depth within 5\,mm of the reference is among the candidates for 79\% of the bad trusted pixels on the unseen objects, and for 64\% on all scans (Fig.~\ref{fig:mechanism}b). An oracle that picks the best candidate per pixel would reduce the bad share of trusted pixels from 7.42\% to 1.54\% and from 3.30\% to 1.20\%. The information needed to repair most errors is therefore already in the matcher; the open problem is choosing among the candidates. Choosing per pixel did not work: neither a DiCE-guided choice nor a small network trained to select an alternative fixed more pixels than it broke (Sec.~\ref{sec:discussion}).

\paragraph{Fringe quality maps.}
In classical fringe analysis, low fringe modulation is the usual indicator of an unreliable phase. Here, fringe modulation and amplitude maps (Gabor amplitude per carrier) are \emph{anti}-correlated with the bad trusted pixels (AUROC 0.18--0.32 on whole scans, 0.41--0.61 on object pixels; Table~\ref{tab:main}). The reason is that the mask already rejects low-contrast pixels. The wrong pixels it keeps lie in high-contrast regions, where the phase is measured well and only the choice of minimum is wrong.

\subsection{Calibration-aware matcher start}
\label{sec:res-uvstart}
On all scans the median coarse-depth error falls from 4.1\,mm ($\zc$) to 1.2\,mm ($\zuv$), and the 90th percentile from 12.7 to 5.2\,mm. Table~\ref{tab:uv} shows the effect on the trusted pixels. On the unseen objects, the share of trusted pixels more than 5\,mm off falls by about a third, from 7.42\% to 5.05\%, and on their object pixels from 25.5\% to 17.4\%. The improvement is not uniform: three of the 41 scans become worse by more than 0.5 percentage points (among them two fossil scans, from 1.96\% to 4.51\% and from 3.44\% to 5.88\%), and one object (restoration) is unchanged. The new start thus reduces the errors at their source but does not remove them, and the detectors are evaluated on both versions of the pipeline (Sec.~\ref{sec:res-shift}). In what follows, ``the pipeline'' refers to the published one, started from $\zc$, unless stated otherwise.

\begin{table}[t]
\centering
\caption{Trusted pixels more than 5\,mm off with the published start ($\zc$) and the calibration-aware start ($\zuv$). Same trust-mask rule; 41 real scans.}
\label{tab:uv}
\begin{tabular}{lrr}
\toprule
group & start $\zc$ & start $\zuv$ \\
\midrule
all scans                             & 3.30\%  & 2.60\% \\
unseen (fossil, benchmark)            & 7.42\%  & 5.05\% \\
unseen, object pixels                 & 25.46\% & 17.44\% \\
all scans, object pixels              & 8.89\%  & 6.93\% \\
\bottomrule
\end{tabular}
\end{table}

\subsection{Detection on real scans}
\label{sec:res-id}
Table~\ref{tab:main} compares all detectors on the trusted pixels of the published pipeline. The supervised error predictors are the best detectors in every group, and the label-free predictor EP12 matches the predictors trained on real labels. DiCE ranks fourth. On whole scans and on unseen objects it is above the matcher cost, the quality maps and all regressor-uncertainty baselines. On object pixels it is level with the snapshot ensemble on unseen objects, and below both ensembles and the matcher cost on seen objects. The gap to EP12 is 0.02 on unseen objects (0.961 vs 0.981) and 0.05 on their object pixels (0.880 vs 0.928). Scan-bootstrap intervals are wide on the 9 unseen scans (DiCE on unseen object pixels 0.843--0.917, EP12 0.904--0.962), but the seed ranges of the two do not overlap.

\begin{figure}[t]
\centering
\includegraphics[width=\linewidth]{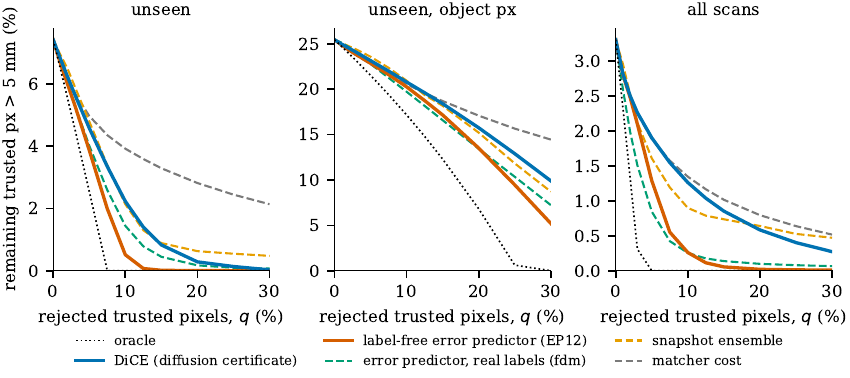}
\caption{Rejection curves on the published pipeline: share of the remaining trusted pixels that are $>5$\,mm off after rejecting the $q$\% most suspicious trusted pixels ($q=0$: the mask alone). Seed 0 of each learned detector. The oracle rejects the bad pixels first.}
\label{fig:rejection}
\end{figure}

The rejection curves (Fig.~\ref{fig:rejection}) show the same order in terms that matter to a user. On the unseen objects, the mask alone leaves 7.4\% bad pixels among the trusted ones. After rejecting the 10\% most suspicious trusted pixels, 0.5\% of the remaining pixels are bad with EP12, 1.4\% with the real-label predictor and 2.2\% with DiCE.

\begin{table}[t]
\centering
\caption{AUROC for wrong trusted pixels ($>5$\,mm), published pipeline. Learned detectors: mean over three seeds (range in brackets). Groups: all scans (41), unseen objects (9), and the same restricted to object pixels. Values below 0.5 indicate a score that points the wrong way.}
\label{tab:main}
\footnotesize\setlength{\tabcolsep}{3.6pt}
\begin{tabular}{llcccc}
\toprule
class & detector & all & unseen & unseen, obj. & all, obj. \\
\midrule
\multirow{3}{*}{free}
 & fringe modulation (min)     & 0.324 & 0.194 & 0.484 & 0.446 \\
 & matcher cost                & 0.892 & 0.855 & 0.782 & 0.851 \\
 & matcher margin              & 0.881 & 0.865 & 0.792 & 0.844 \\
\midrule
\multirow{4}{*}{regressor UQ}
 & deep ensemble (5)           & 0.912 & 0.936 & 0.859 & 0.873 \\
 & snapshot ensemble (5)       & 0.909 & 0.944 & 0.883 & 0.884 \\
 & MC dropout (5)              & 0.834 & 0.780 & 0.614 & 0.762 \\
 & heteroscedastic head        & 0.539 & 0.709 & 0.677 & 0.583 \\
\midrule
\multirow{3}{*}{error predictor}
 & \texttt{fd}, real labels    & 0.953 {\scriptsize[.941,.967]} & 0.965 {\scriptsize[.954,.973]} & 0.915 {\scriptsize[.914,.917]} & 0.903 {\scriptsize[.896,.910]} \\
 & \texttt{fdm}, real labels   & \textbf{0.971} {\scriptsize[.967,.974]} & 0.968 {\scriptsize[.963,.972]} & 0.919 {\scriptsize[.913,.925]} & \textbf{0.940} {\scriptsize[.939,.942]} \\
 & EP12, label-free            & 0.965 {\scriptsize[.959,.970]} & \textbf{0.981} {\scriptsize[.978,.985]} & \textbf{0.928} {\scriptsize[.920,.934]} & 0.923 {\scriptsize[.914,.936]} \\
\midrule
\multirow{3}{*}{certificate}
 & DiCE-Lite (22\,M)           & 0.904 {\scriptsize[.904,.905]} & 0.954 {\scriptsize[.952,.955]} & 0.862 {\scriptsize[.855,.867]} & 0.816 {\scriptsize[.812,.819]} \\
 & DiCE (86\,M)                & 0.919 {\scriptsize[.919,.920]} & 0.961 {\scriptsize[.960,.961]} & 0.880 {\scriptsize[.878,.883]} & 0.844 {\scriptsize[.843,.846]} \\
 & ODE likelihood (early model)& 0.720 & 0.836 & 0.697 & 0.664 \\
\bottomrule
\end{tabular}
\end{table}

\paragraph{Severity.}
A classifier trained at a 5\,mm threshold need not tell how wrong a pixel is, yet for inspection a 30\,mm error matters more than a 6\,mm one. Among the bad trusted pixels, the score of DiCE correlates with the error size (Spearman $\rho$ of 0.11 on unseen objects and 0.27 on all scans; 0.11 and 0.25 on their object pixels), whereas EP12's does not ($-0.00$, 0.04, 0.03, $-0.00$). The \texttt{fdm} predictor lies in between (0.12, 0.04, 0.13, 0.17). Over all trusted pixels, the score of DiCE also has the highest rank correlation with the error on whole scans (0.55 vs 0.38 for EP12 on unseen objects). The AUROC of every detector stays almost flat between a 2\,mm and a 20\,mm threshold, so the ranking of Table~\ref{tab:main} does not depend on the choice of 5\,mm.

\subsection{Detection under distribution shift}
\label{sec:res-shift}
\begin{figure}[t]
\centering
\includegraphics[width=\linewidth]{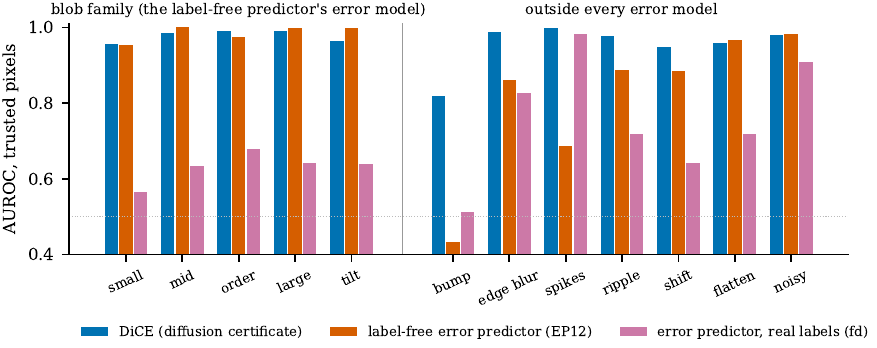}
\caption{AUROC per synthetic error type on trusted-analogue pixels of 80 synthetic test frames (bad: offset $>2$\,mm; good: $\leq0.5$\,mm). Left: the blob family of EP12's training generator. Right: types outside every error model. Dotted line: chance.}
\label{fig:types}
\end{figure}

\paragraph{Unseen error types.}
A detector deployed on new parts will meet errors that nobody anticipated. To test this breadth, twelve synthetic error types are injected into held-out synthetic test frames (80 frames), and the pixels that the mask would trust are scored (Fig.~\ref{fig:types}). Five types share the blob shape of EP12's training generator: small (2--5\,mm), mid (5--60\,mm), one fringe order, large (70--150\,mm) and tilted blobs. Seven lie outside every error model: smooth dents without edges (bump), blurred depth edges, flying pixels (spikes), projector-gamma phase ripple, lost detail (flatten), dense noise, and misregistration (shift).

On the blob family, EP12 is at or near 1.0 and DiCE at 0.96--0.99. Outside it, DiCE wins five of the seven types, most clearly on bump (0.82 vs 0.43, where EP12 is worse than chance), spikes (1.00 vs 0.69), ripple (0.98 vs 0.89), shift (0.95 vs 0.88) and edge blur (0.99 vs 0.86); EP12 is marginally ahead on flatten and noise. The predictor trained on real errors is weak even on synthetic blobs (0.57--0.68), which shows how narrowly it is fitted to the real error population. Tuning also had a cost: it made the label-free predictor better on real data but \emph{worse} outside its error model. Before the crop-size sweep, it reached 0.92 on spikes and 0.90 on edge blur.

\paragraph{Changed pipeline.}\label{sec:res-uv}
Starting the matcher from $\zuv$ (Sec.~\ref{sec:uv}) changes which pixels are wrong, without retraining anything. This is a realistic test: pipelines are updated, and a detector should not have to be retrained each time. DiCE and EP12 never saw pipeline errors, so applying them unchanged is fair. The predictors trained on real errors learned the old pipeline's errors and are applied unchanged as a transfer.

Table~\ref{tab:uvdet} shows the result. DiCE improves in every group, most on the object pixels of all scans (0.844 to 0.893). EP12 is flat on whole scans and drops on the object pixels of unseen objects (0.928 to 0.866), below DiCE (0.889). The predictors trained on the old pipeline's errors lose most there (0.914 to 0.832 and 0.919 to 0.862). The two columns score different sets of wrong pixels (fewer remain with $\zuv$), so this is a statement about each detector's robustness to a pipeline change, not a like-for-like comparison of the two pipelines. One reading, untested, is that EP12's synthetic blobs resemble the patches that the $\zuv$ start removes. Downstream, the lower error rate carries through: under leave-one-object-out calibration (Sec.~\ref{sec:res-risk}), DiCE keeps 86\% instead of 76\% of the trusted pixels at the same risk, and at 80\% coverage the share of unseen points $>5$\,mm off falls about fourfold for every detector (DiCE 1.23\% to 0.31\%, EP12 0.65\% to 0.09\%).

\begin{table}[t]
\centering
\caption{AUROC on the published pipeline ($\zc$) and with the calibration-aware start ($\zuv$), no retraining. Mean over three seeds for DiCE and EP12, one seed for the real-label predictors (applied as a transfer).}
\label{tab:uvdet}
\small
\begin{tabular}{lcccc}
\toprule
detector, $\zc \to \zuv$ & all & unseen & unseen, object & all, object \\
\midrule
DiCE                        & 0.919 $\to$ \textbf{0.941} & 0.961 $\to$ \textbf{0.966} & 0.880 $\to$ \textbf{0.889} & 0.844 $\to$ \textbf{0.893} \\
EP12, label-free            & 0.965 $\to$ 0.964 & 0.981 $\to$ 0.962 & 0.928 $\to$ 0.866 & 0.923 $\to$ 0.914 \\
\texttt{fd}, real labels (transfer)  & 0.941 $\to$ 0.914 & 0.954 $\to$ 0.929 & 0.914 $\to$ 0.832 & 0.902 $\to$ 0.855 \\
\texttt{fdm}, real labels (transfer) & 0.974 $\to$ 0.966 & 0.972 $\to$ 0.958 & 0.919 $\to$ 0.862 & 0.939 $\to$ 0.920 \\
\bottomrule
\end{tabular}
\end{table}

\paragraph{Second regressor.}
The pipeline paper also trained a U-Net regressor from scratch with the same heads and matcher\cite{evans2026physics}. Scoring its output with DiCE, unchanged, gives AUROC 0.933 / 0.961 / 0.884 / 0.862 in the four groups, well above the U-Net's own matcher cost (0.872 / 0.783 / 0.714 / 0.836). DiCE therefore transfers to a different regressor. So does EP12 (0.961--0.975 / 0.972--0.975 / 0.893--0.907 / 0.912--0.934 over three seeds), which stays ahead. The real-label predictor, in contrast, has to be retrained on the U-Net's errors to reach a similar level (0.936--0.972 / 0.897--0.950 / 0.803--0.875 / 0.876--0.939).

\paragraph{Second scanner.}
The strongest shift is a different scanner. Eight scans of a vase were captured on a second rig (baseline 204 vs 166\,mm, different camera and projector focal lengths, and a 4\textdegree{} rotation) and never used before. The pipeline runs unchanged; only the matcher and the reference use the new calibration. The pipeline fails systematically: every scan comes out 65--85\,mm too close (depth ratio 0.82--0.85, close to the baseline ratio 166/204). The error is already present in the coarse depth $\zc$, which the network learned for the first rig, and the matcher follows it to wrong minima. The trust mask nevertheless accepts 55--71\% of the pixels, and every trusted pixel is more than 5\,mm off. This is the failure mode a trust mask must not have.

\begin{figure}[t]
\centering
\includegraphics[width=\linewidth]{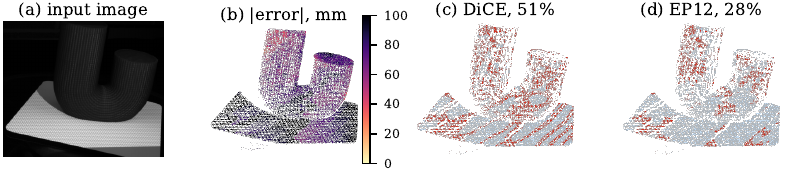}
\caption{Second scanner: one vase scan, where every trusted pixel is wrong (depth ratio 0.82). (a) Input image. (b) Absolute error. (c, d) Trusted pixels flagged (red) at each detector's in-distribution 5\% false-alarm threshold, with the flagged share of this scan; over the 8 vase scans the shares are 38\% and 12\%.}
\label{fig:vase}
\end{figure}

Pixel AUROC is undefined when every pixel is wrong, so the first test is at scan level: does the mean suspicion separate the 8 vase scans from the 41 in-distribution scans? It does for every detector (AUROC 1.0; the \texttt{fd} predictor 0.98), including the free matcher cost, so a gross failure does not go unnoticed. Per pixel, at each detector's in-distribution 5\% false-alarm threshold, DiCE flags 38\% of the (all wrong) trusted vase pixels and EP12 12\% (Fig.~\ref{fig:vase}). The \texttt{fdm} predictor flags 42\%, mostly through the matcher cost it reads as an input, which is itself high on the vase (34\%).

DiCE reacts to the wrong depth, not to the unfamiliar rig. Scored on the vase's \emph{reference} depth, it looks in distribution (scan AUROC 0.44), and it prefers the reference over the pipeline's depth on 91\% of the trusted pixels. It cannot, however, recover the global scale. Scaling the pipeline depth by $0.8$--$1.4$ changes the mean suspicion monotonically on every scan, vase and training rig alike, because the score judges the local consistency between fringes and depth on 128-pixel tiles. Starting the matcher from $\zuv$ with the vase calibration recovers the vase only partly (final depth within 1\,mm: from 0\% to 39\%), because the order head reads $(u,v)$ poorly on the new rig (median 45--73 projector pixels off, against 4--7 on the training rig).

\subsection{Risk control and point-cloud quality}
\label{sec:res-risk}
For an inspection system, the practical question is how many trusted pixels must be rejected to keep the rate of accepted wrong pixels below a target $\alpha$, and whether that guarantee holds on new parts. Conformal risk control\cite{angelopoulos2024crc} answers this question: it chooses a threshold on a calibration set such that the expected risk on new data stays below $\alpha$, provided that calibration and test data are exchangeable (drawn from the same distribution). One threshold per detector is calibrated on the risk ``bad and accepted'' (as a share of trusted pixels), under the deploy and leave-one-object-out (LOOO) splits defined in Sec.~\ref{sec:protocol}.

Table~\ref{tab:downstream} gives the results. Under LOOO at $\alpha=0.5$\%, DiCE keeps its mean risk at the target (0.48\%) while accepting 76\% of the trusted pixels. The error predictors accept more (93\%) but overshoot the target (0.62--0.85\%). The deep and snapshot ensembles also meet it (0.45\% and 0.47\%), but accept only 47\% and 33\% of the trusted pixels. At $\alpha=1$\% DiCE is marginally over (1.06\%) and the ensembles are under. Under the deploy split the guarantee breaks for every detector (DiCE 0.92\%, \texttt{fdm} 0.76\%, EP12 1.28\%, deep ensemble 0.59\% at 55\% coverage), because seen and unseen objects are not exchangeable. A logistic fusion of all detectors puts most weight on the error predictors and does not hold the target either (1.09\% under LOOO).

For the point cloud, the 80\% least suspicious trusted pixels of each unseen scan are kept and back-projected. EP12 gives the cleanest cloud (0.65\% of points $>5$\,mm off, RMSE 1.08\,mm, compared with 7.29\% and 5.24\,mm with the mask alone); DiCE reaches 1.23\% and 1.29\,mm, level with the real-label predictor (1.28\%). The symmetric Chamfer distance, which also penalises missing surface, ranks the detectors the other way at this coverage: 0.98\,mm for DiCE against 1.54\,mm for EP12 (0.82\,mm with the mask alone). EP12's rejections remove more of the correct surface around the wrong patches. Below 80\% coverage, the Chamfer distance of DiCE rises as well.

\begin{table}[t]
\centering
\caption{Downstream use on the published pipeline (seed 0 of each detector). Risk = bad and accepted, \% of trusted pixels; coverage = accepted share of trusted pixels. LOOO: leave-one-object-out calibration, mean over the six held-out objects; deploy: calibrated on the seen objects, tested on the unseen ones (Sec.~\ref{sec:protocol}). Point cloud: unseen scans, 80\% of trusted pixels kept; with the mask alone 7.29\% of points are $>5$\,mm off (RMSE 5.24\,mm), with an oracle 0.14\%.}
\label{tab:downstream}
\footnotesize\setlength{\tabcolsep}{4pt}
\resizebox{\linewidth}{!}{%
\begin{tabular}{lcccc}
\toprule
 & DiCE & EP12 (label-free) & \texttt{fdm} (real labels) & deep ensemble \\
\midrule
LOOO $\alpha=0.5$\%: risk / coverage (\%)   & \textbf{0.48} / 76.4 & 0.85 / 92.5 & 0.62 / 93.5 & 0.45 / 47.0 \\
LOOO $\alpha=1$\%: risk / coverage (\%)     & 1.06 / 84.6 & 1.50 / 94.6 & 1.26 / 95.9 & 0.88 / 74.7 \\
deploy $\alpha=0.5$\%: risk / coverage (\%) & 0.92 / 86.3 & 1.28 / 91.7 & 0.76 / 87.9 & 0.59 / 55.3 \\
cloud: $>5$\,mm (\%) / RMSE / Chamfer (mm)  & 1.23 / 1.29 / 0.98 & \textbf{0.65} / \textbf{1.08} / 1.54 & 1.28 / 1.53 / 0.83 & 1.77 / 2.25 / 0.68 \\
severity $\rho$, bad px (unseen / all)      & \textbf{0.11} / \textbf{0.27} & $-0.00$ / 0.04 & \textbf{0.12} / 0.04 & -- \\
\bottomrule
\end{tabular}}
\end{table}

\subsection{Computational cost}
Table~\ref{tab:cost} gives the time per scan on one GPU. DiCE costs about 27 regressor forward passes; on an RTX 4090 one scoring pass takes 2.9\,s (DiCE-Lite: 1.5\,s). The error predictors are nearly free.

\begin{table}[t]
\centering
\caption{Time per scan on one NVIDIA RTX 4090 (median of 5 runs; matcher on the CPU).}
\label{tab:cost}
\begin{tabular}{lr}
\toprule
component & time per scan \\
\midrule
regressor forward pass (Depth Anything V2 + heads)   & 0.21\,s \\
matcher                                              & 0.40\,s \\
error predictor                                      & 0.01\,s \\
DiCE, denoising score (41 tiles, 48 evaluations each) & 5.5\,s \\
DiCE, ODE likelihood                       & 413\,s \\
\bottomrule
\end{tabular}
\end{table}

\section{Discussion}
\label{sec:discussion}

\paragraph{Specialist versus generalist.}
The in-distribution comparison is fair in its inputs, scans and metric, but it favours the specialist by construction. The error predictors are trained to classify exactly this population of errors, and even the label-free one was tuned with real validation labels and an error range read off the real errors. In that setting they are the better and far cheaper detector, also on unseen objects and on a second regressor, and they are the recommended choice for a fixed pipeline whose error modes are known. The case for DiCE is breadth. It needs no labels and no error model; it detects error types that no error model anticipated; its score ranks severity; its risk calibration survives a change of object at a usable coverage; it gains rather than loses when the pipeline changes; and on a second scanner it flags three times as many wrong pixels as the tuned label-free predictor. Tuning the predictor made it more specialised: better on real data, worse on every one of these shift tests. The two classes are complementary rather than competing, although a simple learned fusion did not combine them usefully.

\paragraph{Per-pixel correction failed.}
DiCE-guided choice among the matcher's alternatives and a selector network trained on the 42 training positions both broke more pixels than they fixed (unseen: 7.42\% to 7.43--7.85\%). Only 0.7\% of the labelled training pixels need an alternative, too few to learn the choice. DiCE judges whole depth maps well (it prefers the reference on 84\% of bad pixels) but cannot rank partial, per-pixel edits. The calibration-aware start works because it changes the seed of the search, not the choice among its results.

\paragraph{Out-of-distribution detection.}
The certificate construction that DiCE follows\cite{raonic2025certificate} is in principle a task-aware OOD detector: any pair of input and output that is unlike the training pairs should receive a low likelihood, whether the cause is a wrong output or an unfamiliar input. The experiments support this principle only in part. The synthetic error types, the changed pipeline and the second scanner all produce wrong outputs, and on these shifts DiCE holds up better than the specialised detectors. On the second scanner, however, DiCE scores the vase's correct reference depth as in distribution (scan AUROC 0.44). In this setting it responds to a wrong depth, not to an unfamiliar rig as such. Whether it also flags unfamiliar inputs that come with a correct depth, such as new surface materials or object classes, requires a dedicated test and is left for future work.

\paragraph{Limitations.}
The unseen group is 9 scans of two objects, and the second scanner a single object; confidence intervals are therefore wide, and new captures of unseen objects are the most valuable addition. Both regressors share the matcher and the heads, so ``second regressor'' is a change within one pipeline family. The noise range of DiCE was fixed before evaluation, but the narrower range mentioned as an ablation was chosen on the evaluation scans. The error-type suite is synthetic. Finally, DiCE costs about 27 regressor passes per scan, which suits inspection at seconds per part but not video rate.

\section{Conclusion}
\label{sec:conclusion}
We presented DiCE, a diffusion certificate that flags wrong pixels in the depth of a learned single-shot FPP pipeline without any error labels, together with an audit of that pipeline's trust mask and a calibration-aware start for its matcher. The audit shows that the trust mask accepts wrong pixels at a rate that matters for inspection (7.4\% on unseen objects), in coherent patches that a local consistency test cannot see. These errors are wrong minima of the four-carrier phase cost, seeded by a biased coarse depth; the correct depth is usually among the matcher's alternatives, and starting the matcher from the network's triangulated projector coordinates removes a third of them without retraining. To flag what remains, supervised error predictors are the best choice when the pipeline and its error modes are fixed. DiCE, trained only on correct pairs, is the more general detector: it needs no error labels, holds up under unanticipated error types, a changed pipeline and a change of object for risk calibration, and points to the wrong pixels when the scanner itself changes, at the price of seconds per scan and a lower in-distribution accuracy.


\IfFileExists{spiebib.bst}{\bibliographystyle{spiebib}}{\bibliographystyle{unsrt}}
\bibliography{refs}

\end{document}